\documentclass[10pt,twocolumn,letterpaper]{article}
\usepackage[pagenumbers]{cvpr}
\usepackage{adjustbox}
\usepackage{multirow}
\usepackage{colortbl}

\definecolor{colorFirst}{HTML}{F59194}
\definecolor{colorSecond}{HTML}{FAC791}
\definecolor{modRGB}{HTML}{00A651}
\definecolor{modMono}{HTML}{7030A0}
\definecolor{modNIR}{HTML}{FF0000}
\definecolor{modPolar}{HTML}{0070C0}
\definecolor{modMS}{HTML}{F28C28}

\newcommand{\resultFirst}[1]{\cellcolor{colorFirst}\textbf{#1}}
\newcommand{\resultSecond}[1]{\cellcolor{colorSecond}\textbf{#1}}
\DeclareRobustCommand{\resultFirstLabel}[1]{\colorbox{colorFirst}{\textbf{#1}}}
\DeclareRobustCommand{\resultSecondLabel}[1]{\colorbox{colorSecond}{\textbf{#1}}}
\newcommand{\ablationDecrease}[1]{\textcolor{red}{\scriptsize(-#1)}}
\newcommand{\ablationIncrease}[1]{\textcolor{green!50!black}{\scriptsize(+#1)}}

\newcommand{\groupedHeader}[1]{\multirow{2}{*}[-\dimexpr(\aboverulesep+\cmidrulewidth+\belowrulesep)/2\relax]{#1}}

\definecolor{cvprblue}{rgb}{0.21,0.49,0.74}
\usepackage[pagebackref,breaklinks,colorlinks,allcolors=cvprblue]{hyperref}

\def\confName{CVPR}
\def\confYear{2027}

\title{PoseSpecGS: Pose-Aligned Multimodal Gaussian Splatting with Spectrum-Response Rendering}
\author{
    Tao Cheng$^{1*}$ \quad Xingxuan Li$^{1*}$ \quad Yuanhang Lei$^{1\ddagger}$ \quad Weiran Shi$^{1}$\\
    Minghao Feng$^{1}$ \quad Zesong Yang$^{1}$ \quad Hujun Bao$^{1}$ \quad Zhaopeng Cui$^{1\dagger}$\\
    $^{1}$State Key Laboratory of CAD\&CG, Zhejiang University
}
\hypersetup{
    pdftitle={\thetitle},
    pdfauthor={Tao Cheng, Xingxuan Li, Yuanhang Lei, Weiran Shi, Minghao Feng, Zesong Yang, Hujun Bao, Zhaopeng Cui}
}

\begin{document}

\twocolumn[{
    \maketitle
    \begin{center}
    \begin{minipage}{\textwidth}
    \captionsetup{type=figure}
    \centering
    \includegraphics[width=\linewidth]{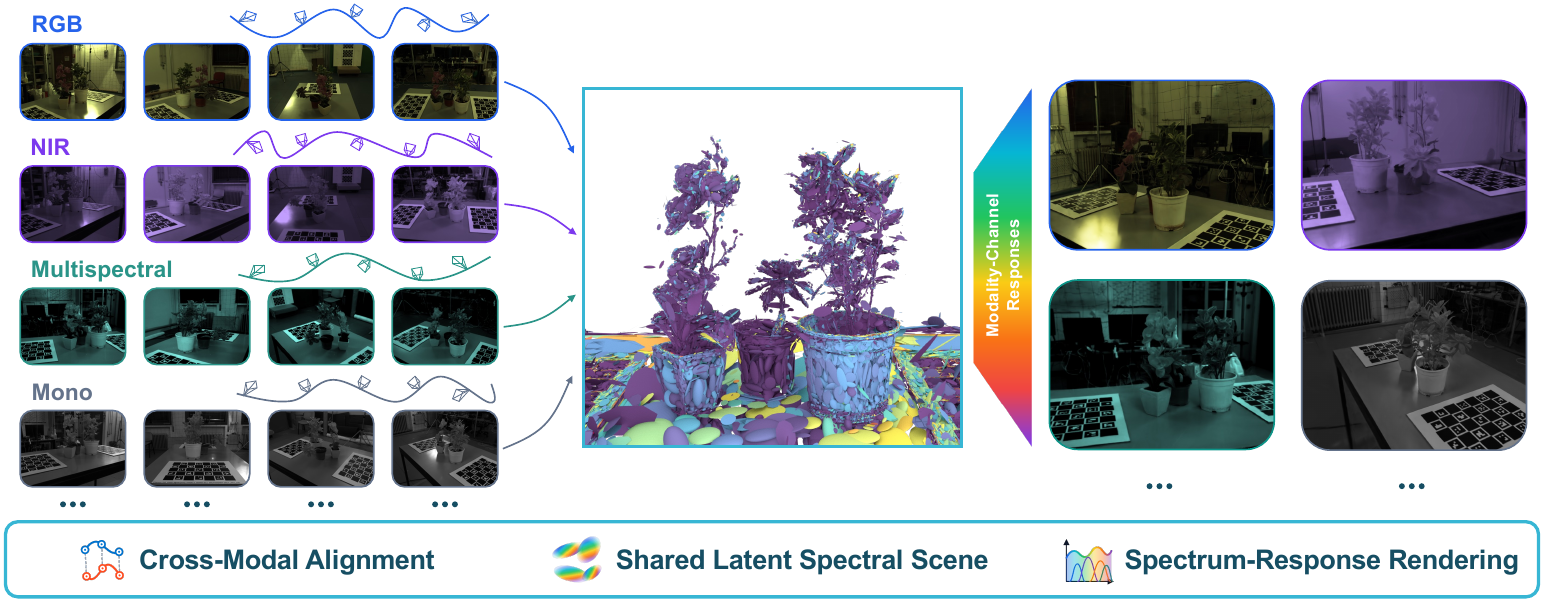}
    \caption{PoseSpecGS synthesizes multimodal novel views from RGB, near-infrared, multispectral, and monochrome observations without known rig extrinsics or synchronization. Cross-Modal Alignment registers auxiliary cameras and refines their poses; Spectrum-Response Rendering synthesizes modality-specific images from the shared Latent Spectral Scene Representation.}
    \label{fig:teaser}
    \end{minipage}
    \end{center}
}]

\begingroup
\renewcommand{\thefootnote}{\fnsymbol{footnote}}
\footnotetext[1]{Equal contribution.\quad $^{\ddagger}$Project lead.\quad $^{\dagger}$Corresponding author.}
\endgroup

\begin{abstract}
Multimodal novel-view synthesis aims to reconstruct a unified scene representation from images acquired by sensors with distinct image-formation characteristics.
However, modality-dependent appearance and inaccurate camera poses hinder learning a compact, reusable representation.
We present PoseSpecGS, a pose-aligned Gaussian splatting method with spectrum-response rendering for multimodal novel-view synthesis.
Inspired by sensor spectral responses, we first introduce Spectrum-Response Rendering, which synthesizes modality-specific images from alpha-composited shared Gaussian spectral features using compact modality-channel response operators.
To address pose inaccuracies, we further introduce Cross-Modal Alignment, which registers auxiliary-modality cameras to an RGB structure-from-motion backbone and jointly refines their poses and scene parameters using RGB-guided reprojection consistency, without known rig extrinsics or synchronized frame correspondences.
The representation supports static and time-conditioned multimodal reconstruction.
Moreover, shared response operators pretrained across scenes enable zero-shot one-to-multimodal transfer under RGB-only supervision.
Experiments demonstrate state-of-the-art reconstruction quality on the evaluated benchmarks, with reduced model storage and fewer training iterations.
Project page: \url{https://zju3dv.github.io/PoseSpecGS/}.
\end{abstract}

\section{Introduction}
\label{sec:introduction}

RGB-based 3D reconstruction has made remarkable progress in recovering scene geometry and appearance~\cite{mildenhall2020nerf, kerbl2023gaussiansplatting, lu2024scaffoldgs}, but RGB observations capture only visible-light appearance.
Multimodal image collections provide complementary measurements of the same scene across spectral bands and sensing modalities, each with distinct image-formation characteristics.
A unified 3D representation should therefore share scene structure across modalities while preserving modality-specific appearance.

Extending RGB-centric reconstruction to practical multimodal capture presents two coupled challenges.
First, existing representative approaches model modality-specific appearance through separate fields or jointly predict all modality channels from shared features using a nonlinear decoder~\cite{lin2024thermalnerf,lu2025thermalgaussian,gu2025mmone,meyer2025multispectralgs}.
While joint decoding captures cross-modal dependencies implicitly, learning a compact, reusable representation that explicitly separates shared scene features from modality-channel responses remains challenging.
Second, many multimodal reconstruction systems~\cite{lu2025thermalgaussian, lincetto2025multimodalstudio} rely on synchronized acquisition or calibrated sensor rigs to establish cross-modal alignment, limiting their applicability to independently acquired observations.
Even after initial alignment, residual pose inaccuracies can be absorbed by flexible appearance models, conflating modality-dependent appearance with geometric misalignment.
These limitations motivate a central question: \emph{Can we learn a compact, reusable scene representation for multimodal novel-view synthesis from overlapping heterogeneous sensor observations without using known rig extrinsics or synchronization?}

We introduce PoseSpecGS, a Gaussian splatting framework for multimodal novel-view synthesis, with Spectrum-Response Rendering for shared scene modeling and Cross-Modal Alignment for camera registration and pose refinement (Fig.~\ref{fig:teaser}).
Inspired by the role of sensor spectral responses in image formation, we represent multimodal appearance using shared per-Gaussian spectral features.
Spectrum-Response Rendering synthesizes modality-specific images by applying compact, learned modality-channel response operators to the alpha-composited feature image.
This formulation allows observations across modalities to jointly constrain a shared representation while preserving modality-specific appearance.
The representation further supports time-conditioned appearance modeling.
Moreover, the separately parameterized modality-channel response operators provide an interface for cross-scene reuse; shared response operators pretrained across multimodal scenes enable zero-shot one-to-multimodal transfer under RGB-only reconstruction supervision.

Accurate cross-modal alignment is essential for learning this shared representation, as pose errors can substantially degrade reconstruction quality.
To this end, we propose Cross-Modal Alignment, which registers auxiliary-modality cameras to an RGB structure-from-motion backbone without known rig extrinsics or synchronized frame correspondences.
During Gaussian optimization, RGB-guided reprojection consistency between auxiliary-view RGB proxy images and nearby RGB observations constrains the joint refinement of auxiliary-camera poses and scene parameters.
This joint optimization produces refined auxiliary-camera poses and a shared spectral scene representation, enabling high-quality multimodal novel-view synthesis through Spectrum-Response Rendering.

Our contributions are:
(1) We present \textbf{PoseSpecGS}, a pose-aligned Gaussian splatting method with spectrum-response rendering for high-quality multimodal novel-view synthesis;
(2) We introduce \textbf{Spectrum-Response Rendering}, which applies compact modality-channel response operators to shared spectral features for static and time-conditioned multimodal reconstruction.
Moreover, shared response operators pretrained across scenes enable zero-shot one-to-multimodal transfer under RGB-only supervision;
(3) We develop \textbf{Cross-Modal Alignment} to register auxiliary-modality cameras to an RGB structure-from-motion backbone and jointly refine their poses and scene parameters using RGB-guided reprojection consistency, without known rig extrinsics or synchronized frame correspondences;
(4) Experiments demonstrate state-of-the-art reconstruction quality on the evaluated benchmarks, with reduced model storage and fewer training iterations.

\section{Related Work}
\label{sec:related-work}

\noindent\textbf{Multimodal neural rendering.}
NeRF and 3DGS underpin novel-view synthesis~\cite{mildenhall2020nerf,kerbl2023gaussiansplatting}, with cross-spectral, multispectral, and hyperspectral extensions~\cite{poggi2022xnerf,chen2024hsnerf}.
Thermal3D-GS models thermal image formation~\cite{chen2024thermal3dgs}, while PhysIR-Splat models emission, reflection, and atmospheric attenuation~\cite{gao2026physir}.
ThermalGaussian and MMOne integrate RGB--thermal observations through regularization or decomposition~\cite{lu2025thermalgaussian,gu2025mmone}.
MultimodalStudio unifies diverse sensing modalities~\cite{lincetto2025multimodalstudio}, while SPoILeR uses multi-scene pretraining and latent regularization for RGB-supervised multimodal reconstruction~\cite{lincetto2026spoiler}.
For spectral imagery, SOC-GS enforces spatial consistency, TIMS optimizes modality-specific spherical harmonics, and MS-Splatting decodes shared Gaussian features before compositing~\cite{guo2025socgs,grun2025multispectralintegration,meyer2025multispectralgs}.
FeatSplat alpha-composites Gaussian features before screen-space decoding~\cite{martins2024featsplat}.
Other spectral representations use latent compression or spectral attributes~\cite{thirgood2025hypergs,sinha2024spectralgaussians}.
NTR-Gaussian and ETGS incorporate thermodynamic evolution~\cite{yang2025ntrgaussian,wang2026etgs}.
Recent work also combines 3DGS with physics-based models to simulate object dynamics~\cite{xie2023physgaussian,zhong2024springgaus,zhang2024physdreamer} and support animation, motion reconstruction, and scene editing~\cite{lei2026physskin,lei2026physskingeneralizableselfsupervisedneural,lei2026diffwind,yang2026megas}.
PoseSpecGS combines shared spectral-feature compositing with compact linear modality-channel response operators and RGB-guided cross-modal alignment.

\noindent\textbf{Cross-modal pose estimation and refinement.}
Cross-modal appearance differences motivate specialized matching methods~\cite{tuzcuoglu2024xoftr,ren2025minima}.
Existing multimodal systems align independently reconstructed streams or jointly optimize cross-spectral poses and scene content~\cite{poggi2022xnerf,guo2025socgs}.
Reference-based localization combines retrieval and correspondence estimation~\cite{sarlin2019hloc}, while neural rendering methods refine uncertain cameras through image and consistency losses~\cite{lin2021barf,truong2023sparf,fu2024cf3dgs}.
PoseSpecGS localizes auxiliary views in an RGB SfM frame and uses RGB-guided reprojection consistency between auxiliary-view RGB proxy images and corresponding RGB observations for train-time pose refinement.

\section{Method}
\label{sec:method}

PoseSpecGS addresses multimodal novel-view synthesis from heterogeneous sensor images:
\begin{equation}
    \mathcal{D}=\{\mathbf{I}_m^{(n)} \mid m=1,\ldots,M,\ n=1,\ldots,N_m\},
    \label{eq:input-set}
\end{equation}
where $\mathbf{I}_m^{(n)}\in\mathbb{R}^{H_m^{(n)}\times W_m^{(n)}\times C_m}$ has $C_m$ sensing channels and known intrinsics $\mathbf{K}_m^{(n)}$, with each view's camera pose $\mathbf{T}_m^{(n)}\in SE(3)$ to be estimated.

\begin{figure*}[tp]
    \centering
    \includegraphics[width=\linewidth]{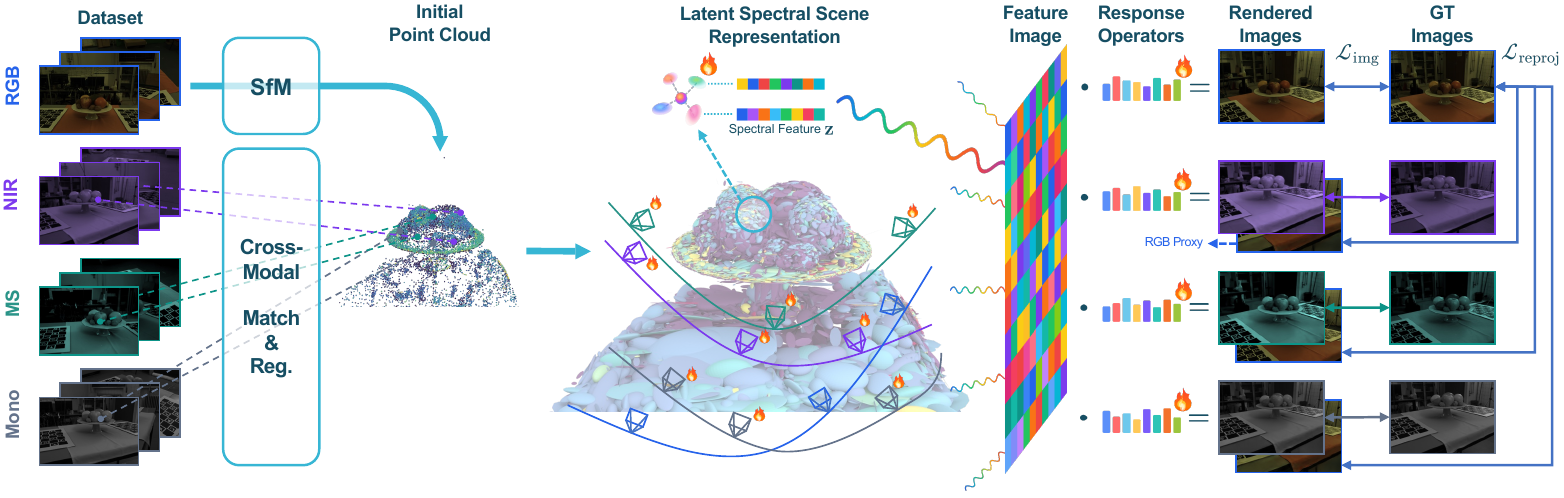}
    \caption{Overview of PoseSpecGS. Cross-Modal Alignment registers auxiliary observations to an RGB SfM backbone and refines their poses with RGB-guided reprojection, while Spectrum-Response Rendering maps the feature image of the Latent Spectral Scene Representation to modality-specific rendered images.}
    \label{fig:pipeline}
\end{figure*}

Fig.~\ref{fig:pipeline} outlines PoseSpecGS: Cross-Modal Alignment registers auxiliary cameras to an RGB SfM reconstruction for learning a Latent Spectral Scene Representation, and Spectrum-Response Rendering maps its composited spectral features to modality-specific rendered channels.
The base formulation assumes static scenes, calibrated intrinsics, and sufficient overlap between each auxiliary view and the RGB images.
We do not require synchronized frame correspondences or known cross-sensor extrinsics; observation counts and frame indices may differ across modalities.

\subsection{Preliminaries: 3D Gaussian Splatting}
\label{ssec:3dgs_preliminaries}

3D Gaussian Splatting~\cite{kerbl2023gaussiansplatting} represents a scene as a set of anisotropic Gaussian primitives $\mathcal{G}=\{G_i\}_{i=1}^{N}$.
In the standard RGB formulation, each primitive is parameterized by:
\begin{equation}
    G_i=\{\boldsymbol{\mu}_i,\mathbf{R}_i,\mathbf{s}_i,\alpha_i,\mathbf{c}_i\},
    \label{eq:3dgs-primitive}
\end{equation}
where $\boldsymbol{\mu}_i\in\mathbb{R}^{3}$ is the center, $\mathbf{R}_i\in SO(3)$ is the orientation, $\mathbf{s}_i\in\mathbb{R}_{+}^{3}$ is the scale, $\alpha_i\in[0,1]$ is the opacity, and $\mathbf{c}_i$ is the color.
The 3D covariance is:
\begin{equation}
    \boldsymbol{\Sigma}_i
    =\mathbf{R}_i\mathbf{S}_i\mathbf{S}_i^{\top}\mathbf{R}_i^{\top},
    \qquad
    \mathbf{S}_i=\mathrm{diag}(\mathbf{s}_i).
    \label{eq:3dgs-covariance}
\end{equation}
For a camera view, each visible Gaussian is projected to the image plane and contributes the screen-space opacity:
\begin{equation}
    a_i(\mathbf{p})
    =
    \alpha_i
    \exp\!\left(
    -\tfrac{1}{2}
    (\mathbf{p}-\boldsymbol{\mu}'_i)^{\top}
    (\boldsymbol{\Sigma}'_i)^{-1}
    (\mathbf{p}-\boldsymbol{\mu}'_i)
    \right),
    \label{eq:3dgs-opacity}
\end{equation}
where $\boldsymbol{\mu}'_i$ and $\boldsymbol{\Sigma}'_i$ are the projected mean and covariance.
In approximate front-to-back visibility order, alpha compositing gives the pixel color:
\begin{equation}
\begin{aligned}
    \mathbf{C}(\mathbf{p}) &= \sum_i T_i(\mathbf{p})\,a_i(\mathbf{p})\,\mathbf{c}_i, \\
    T_i(\mathbf{p}) &= \prod_{k<i}\left(1-a_k(\mathbf{p})\right).
\end{aligned}
\label{eq:standard-alpha-compositing}
\end{equation}
PoseSpecGS retains this projection, visibility ordering, and alpha-compositing rule, but replaces the RGB color $\mathbf{c}_i$ with the learned spectral feature $\mathbf{z}_i$ in Sec.~\ref{ssec:scene_representation}.

\subsection{Latent Spectral Scene Representation}
\label{ssec:scene_representation}

PoseSpecGS represents a scene using a shared scaffold of Gaussian primitives whose geometry, opacity, and spectral features are optimized jointly from all available training modalities.
Each primitive carries a $D$-dimensional spectral feature in a learned latent basis rather than samples of a calibrated or wavelength-continuous spectrum.
We refer to the shared $D$-dimensional space in which Gaussian and composited spectral features are expressed as the spectral feature space.

\noindent\textbf{Anchor-based primitives and spectral features.}
Following Scaffold-GS~\cite{lu2024scaffoldgs}, we maintain anchors $\mathcal{A}=\{(\mathbf{a}_j,\mathbf{h}_j)\}_{j=1}^{N_a}$, where $\mathbf{a}_j\in\mathbb{R}^3$ is an anchor position and $\mathbf{h}_j\in\mathbb{R}^{F}$ is a learnable anchor code.
Each anchor stores $R$ local offsets and anchor scales that instantiate $R$ local Gaussians.
The anchor-decoding stage comprises separate branches for opacity, Gaussian geometry, and spectral features.
For a query camera, let $\mathbf{d}_j$ be the unit direction from the camera center to anchor $\mathbf{a}_j$.
The three branches produce:
\begin{equation}
\begin{aligned}
    \{\widetilde{\alpha}_{j,r}\}_{r=1}^{R} &= \mathcal{F}_{\alpha}(\mathbf{h}_j), \\
    \{(\widetilde{\mathbf{s}}_{j,r},\mathbf{q}_{j,r})\}_{r=1}^{R} &= \mathcal{F}_{\mathrm{geo}}(\mathbf{h}_j,\mathbf{d}_j), \\
    \{\mathbf{z}_{j,r}\}_{r=1}^{R} &= \mathcal{F}_{\mathrm{spec}}(\mathbf{h}_j,\mathbf{d}_j).
\end{aligned}
\label{eq:anchor-decoder-branches}
\end{equation}
Here, $\widetilde{\alpha}_{j,r}$ is a tanh opacity score, $(\widetilde{\mathbf{s}}_{j,r},\mathbf{q}_{j,r})$ parameterizes Gaussian scale and rotation, and $\mathbf{z}_{j,r}\in\mathbb{R}^{D}$ is the spectral feature of local Gaussian $(j,r)$.
Only local Gaussians with positive opacity scores are retained for rasterization, and we set $\alpha_{j,r}=\widetilde{\alpha}_{j,r}$ for each retained Gaussian.
These branches are shared across reflected-light modalities, so the number of scene primitives and their geometric parameters do not grow with the number of sensing channels.
The thermal branch shares anchors and base geometry with RGB but learns separate features for thermal intensity.

\noindent\textbf{Time-varying appearance.}
For scenes with time-varying multimodal properties, such as thermal evolution, our static formulation supports a simple and effective extension.
We condition anchor codes on normalized scene time $t\in[0,1]$:
\begin{equation}
\begin{aligned}
    \gamma(t) &= [t,\{\sin(2^k t)\}_{k=0}^{L-1},\{\cos(2^k t)\}_{k=0}^{L-1}],\\
    \mathbf{h}_j(t) &= \mathbf{h}_j+\mathbf{W}_t\gamma(t)+\mathbf{b}_t.
\end{aligned}
    \label{eq:time-conditioning}
\end{equation}
Here $L$ is the number of frequency pairs, giving a $(2L+1)$-dimensional encoding.
The zero-initialized affine layer produces an $F$-dimensional offset for spectral feature and opacity prediction, while scene geometry remains time-independent.

\noindent\textbf{Spectral-feature compositing.}
Using the screen-space opacities and transmittances in Sec.~\ref{ssec:3dgs_preliminaries}, we composite the spectral features of retained local Gaussians $i=(j,r)$ along each camera ray:
\begin{equation}
    \bar{\mathbf{z}}_{\mathbf{p}}
    =
    \sum_i
    T_i(\mathbf{p})\,a_i(\mathbf{p})\,\mathbf{z}_i,
    \label{eq:spectral-feature-compositing}
\end{equation}
where $\bar{\mathbf{z}}_{\mathbf{p}}\in\mathbb{R}^{D}$ is the composited spectral feature at pixel $\mathbf{p}$.
Collecting the composited spectral features over all pixels yields the feature image $\bar{\mathbf{Z}}\in\mathbb{R}^{H\times W\times D}$.
We denote the anchors, anchor codes, stored offsets and scales, and shared anchor-decoder parameters by $\Theta_{\mathrm{scene}}$.

\subsection{Spectrum-Response Rendering}
\label{ssec:response_rendering}

\begin{figure}[tbp]
    \centering
    \includegraphics[width=0.8\linewidth]{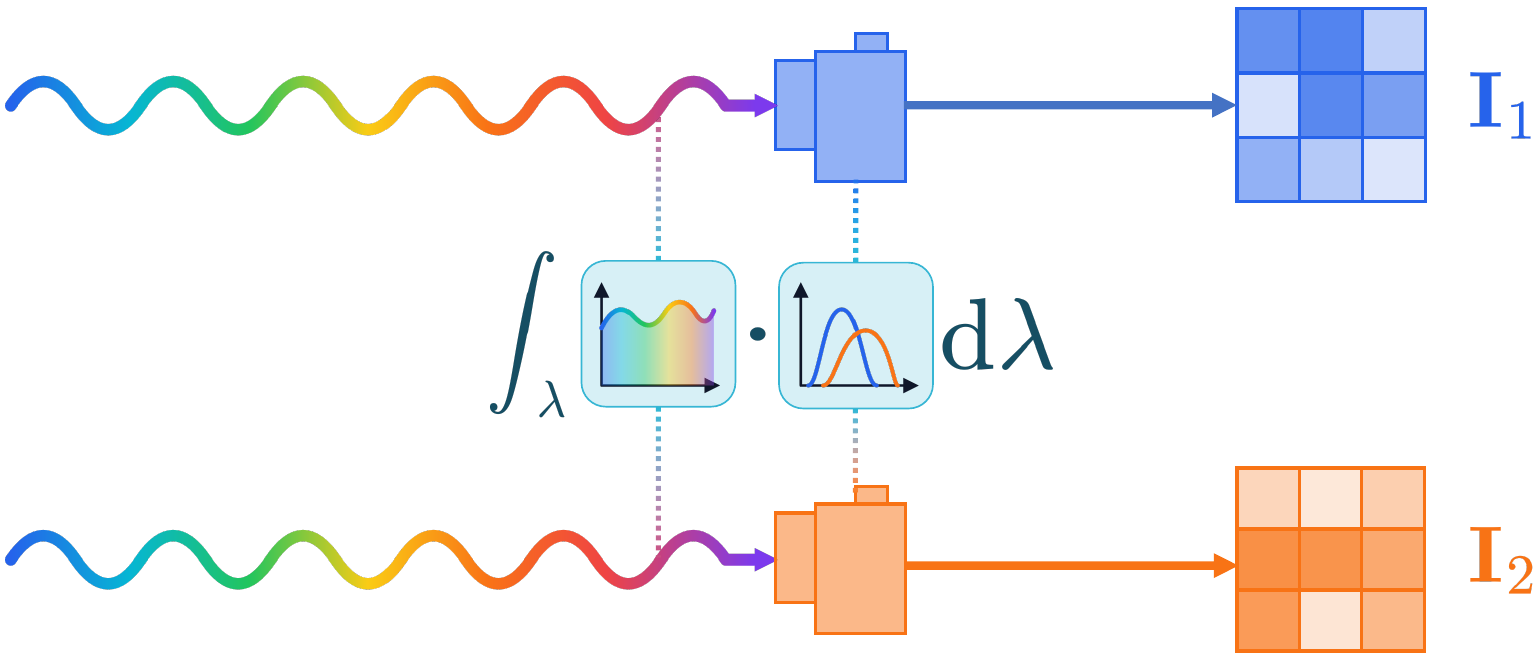}
    \caption{Image-formation model.}
    \label{fig:image-formation}
\end{figure}

Fig.~\ref{fig:image-formation} illustrates the physical image-formation model that motivates our Spectrum-Response Rendering design.
For an RGB, monochrome, near-infrared, or multispectral intensity channel $c$ of modality $m$, the measured value can be modeled as an integral of wavelength-dependent radiance $\mathcal{L}_{\mathbf{p}}(\lambda)$ against a physical sensor response function~\cite{kawakami_camera_2013}:
\begin{equation}
    I_{m,c}(\mathbf{p}) \propto
    \int \mathcal{L}_{\mathbf{p}}(\lambda)\,r^{\mathrm{phys}}_{m,c}(\lambda)\,d\lambda,
    \label{eq:continuous-response}
\end{equation}

where $I_{m,c}(\mathbf{p})$ denotes the ground-truth channel value for channel $c$ in modality $m$ at pixel $\mathbf{p}$, and $r^{\mathrm{phys}}_{m,c}(\lambda)$ is the corresponding physical sensor response function.
PoseSpecGS adopts this structure as a design prior to learn a task-oriented factorization of multimodal observations, rather than to recover calibrated spectra or physical sensor response functions.
For modality $m$ with $C_m$ channels, we collect its modality-channel response operators as $\mathbf{R}_m=[\mathbf{r}_{m,1},\ldots,\mathbf{r}_{m,C_m}]\in\mathbb{R}^{D\times C_m}$ and its response biases as $\mathbf{b}_m=[b_{m,1},\ldots,b_{m,C_m}]^{\top}$.
The predicted modality observation is then obtained by applying these response operators to the composited spectral feature:
\begin{equation}
    \widehat{\mathbf{I}}_{m}(\mathbf{p})=
    \boldsymbol{\psi}_m\!\left(\mathbf{R}_m^{\top}\bar{\mathbf{z}}_{\mathbf{p}}+\mathbf{b}_m\right),
    \label{eq:channel-response}
\end{equation}
where $\widehat{\mathbf{I}}_{m}(\mathbf{p})\in\mathbb{R}^{C_m}$ is the rendered channel vector, $\mathbf{r}_{m,c}$ and $b_{m,c}$ parameterize channel $c$, and $\boldsymbol{\psi}_m$ applies a sigmoid componentwise.
This explicit parameterization supports cross-scene reuse with frozen channel mappings and additional-channel adaptation with the existing scene representation frozen.

\subsection{Cross-Modal Alignment}
\label{ssec:pose_align}
\noindent\textbf{RGB backbone localization.}
We first reconstruct the RGB views with COLMAP SfM~\cite{schoenberger2016sfmrevisited} to establish a global coordinate frame, RGB camera poses, and sparse 3D points:
\begin{equation}
    \mathcal{B}_{\mathrm{rgb}}
    =
    \left(
    \{\mathbf{T}_{\mathrm{rgb}}^{(v)}\}_{v=1}^{N_{\mathrm{rgb}}},
    \{\mathbf{X}_{\ell}\}_{\ell=1}^{N_{\mathrm{pts}}}
    \right),
\label{eq:rgb-backbone}
\end{equation}
where $\mathbf{T}_{\mathrm{rgb}}^{(v)}$ is the world-to-camera pose of RGB image $v$ and $N_{\mathrm{pts}}$ is the number of RGB-frame sparse 3D points $\mathbf{X}_{\ell}$.
For each auxiliary image $\mathbf{I}_m^{(u)}$ with $m\neq\mathrm{rgb}$, we retrieve overlapping RGB support views using AnyThermal~\cite{maheshwari2026anythermal} for RGB--thermal retrieval and DINOv3~\cite{simeoni2025dinov3} otherwise.
MINIMA~\cite{ren2025minima} then establishes cross-modal 2D--2D matches.
Because RGB keypoints are associated with tracks in $\mathcal{B}_{\mathrm{rgb}}$, these matches induce 2D--3D correspondences $\mathcal{M}_u=\{(\mathbf{u}_k,\mathbf{X}_k)\}$ between auxiliary pixels and RGB-frame 3D points.
We estimate an initial auxiliary world-to-camera pose with robust PnP:
\begin{equation}
\begin{aligned}
\mathbf{T}_m^{(u,\mathrm{PnP})}
&= \operatorname*{arg\,min}_{\mathbf{T}\in SE(3)}
\sum_{(\mathbf{u}_k,\mathbf{X}_k)\in\mathcal{M}_u} \\
&\quad \rho\!\left(
\left\|\mathbf{u}_k-\pi\!\left(\mathbf{K}_m^{(u)},\,\mathbf{T}(\mathbf{X}_k)\right)\right\|_2^2
\right),
\end{aligned}
\label{eq:pnp}
\end{equation}
where $\pi(\cdot,\cdot)$ projects a 3D point using camera intrinsics $\mathbf{K}_m^{(u)}$ and candidate pose $\mathbf{T}$, and $\rho(\cdot)$ is the robust penalty used by the PnP estimator.
Offline auxiliary-only bundle adjustment jointly refines the auxiliary-camera extrinsics while keeping the RGB poses and sparse points fixed.
We use the adjusted pose as the initial pose $\mathbf{T}_m^{(u,0)}$ for local refinement.
If adjustment fails, we use the pose of the nearest registered view in DINOv3 feature space within the same scene and modality.

\noindent\textbf{Bounded train-time pose refinement.}
Residual errors after localization can still be absorbed by the scene representation and produce blurred geometry or cross-modal artifacts.
For each auxiliary view $m\neq\mathrm{rgb}$, we therefore optimize a local six-DoF residual $\delta\boldsymbol{\xi}_m^{(n)}=[\delta\mathbf{t}_m^{(n)},\delta\boldsymbol{\omega}_m^{(n)}]\in\mathbb{R}^{6}$ around its initialized world-to-camera pose $\mathbf{T}_{m}^{(n,0)}$:
\begin{equation}
\begin{aligned}
    \Delta\mathbf{T}_m^{(n)} &= \mathrm{Exp}_{SE(3)} \!\left(\delta\boldsymbol{\xi}_m^{(n)}\right), \\
    \mathbf{T}_m^{(n)} &= \Delta\mathbf{T}_m^{(n)}\mathbf{T}_{m}^{(n,0)},
\end{aligned}
\label{eq:pose-refine}
\end{equation}
where $\mathrm{Exp}_{SE(3)}(\cdot)$ maps the residual to $SE(3)$ and left-multiplies the initialized world-to-camera transform.
The RGB poses remain frozen, whereas auxiliary pose residuals are optimized jointly with the scene parameters by gradient descent.
We clip pose gradients and clamp translation and rotation residuals.

\noindent\textbf{Cross-modal RGB-guided reprojection consistency.}
We leverage within-modality RGB reprojection consistency as a common photometric reference.
Shared geometry links RGB and auxiliary modalities, allowing RGB-guided reprojection consistency to regularize joint scene and auxiliary-pose optimization.
Specifically, we render an RGB proxy $\widehat{\mathbf{I}}_{\mathrm{rgb}}^{q}$ and z-depth $\widehat{\mathbf{D}}_{z}^{q}$ from the shared scene at the current pose of auxiliary view $q=(m,n)$.
For each nearby RGB reference $v\in\mathcal{V}_{\mathrm{rgb}}(q)$, the depth defines a warp $\mathcal{W}_{q\rightarrow v}$ and a valid pixel set $\Omega_{q,v}$ with positive finite depth, in-frame projection, and sufficient rendered-alpha support.
Let $\mathcal{V}_{q}^{+}$ contain the references with sufficient valid support; then:
\begin{equation}
\begin{aligned}
\mathcal{L}_{\mathrm{reproj}}
&= \mathbb{E}_{q\sim\mathcal{U}}
\frac{1}{|\mathcal{V}_{q}^{+}|}
\sum_{v\in\mathcal{V}_{q}^{+}}
\frac{1}{C|\Omega_{q,v}|}
\sum_{\mathbf{p}\in\Omega_{q,v}} \\
&\quad \left\|
\widehat{\mathbf{I}}_{\mathrm{rgb}}^{q}(\mathbf{p})
-
\mathbf{I}_{\mathrm{rgb}}^{v}
\left(\mathcal{W}_{q\rightarrow v}(\mathbf{p};\widehat{\mathbf{D}}_{z}^{q})\right)
\right\|_1 .
\end{aligned}
\label{eq:reprojection-loss}
\end{equation}
Here, $\mathcal{U}$ contains the auxiliary views sampled during training, $C$ is the number of RGB proxy channels, and views with $\mathcal{V}_{q}^{+}=\emptyset$ contribute zero.
This provides a geometry-sensitive consistency signal in the RGB domain without directly using auxiliary-modality renderings.

We combine $\ell_1$, D-SSIM, and cross-modal RGB-guided reprojection consistency:
\begin{equation}
\begin{aligned}
    \mathcal{L}_{\mathrm{task}}
    &=
    (1-\lambda_{\mathrm{ssim}})\mathcal{L}_1
    +
    \lambda_{\mathrm{ssim}}\mathcal{L}_{\mathrm{D\text{-}SSIM}} \\
    &\quad +
    \lambda_{\mathrm{reproj}}\mathcal{L}_{\mathrm{reproj}},
\end{aligned}
    \label{eq:task-loss}
\end{equation}
where $\lambda_{\mathrm{ssim}}$ and $\lambda_{\mathrm{reproj}}$ weight structural similarity and reprojection consistency, respectively.

\section{Experiments}
\label{sec:experiments}

\subsection{Datasets and Implementation Details}
\label{ssec:datasets}

\noindent\textbf{Datasets.}
We use three real-world datasets for static multimodal reconstruction.
\textbf{RGBT-Scenes}~\cite{lu2025thermalgaussian} contains over 1,000 paired RGB/thermal images from ten scenes; \textbf{MMS-DATA}~\cite{lincetto2025multimodalstudio} contains 32 scenes captured from 50 viewpoints in RGB, Mono, NIR, Polar, and MS; and the \textbf{MS-Splatting dataset}~\cite{meyer2025multispectralgs} provides RGB, green, red, red-edge, and NIR channels.
For fair comparison, we evaluate all five MMS-DATA modalities, including Polar, which lies outside our modeling scope; we do not claim physically accurate polarization modeling.
We additionally evaluate the temporal extension on the \textbf{RHD dataset}~\cite{wang2026etgs}, which provides aligned RGB and dynamic thermal observations of ten scenes.

\noindent\textbf{Implementation details.}
We use each dataset's official split and report PSNR, SSIM~\cite{wang2004ssim}, and LPIPS~\cite{zhang2018lpips}.
On the MS-Splatting dataset, we also report SAM, SCM, and SID following Meyer et al.~\cite{meyer2025multispectralgs}.
We construct the RGB SfM backbone with COLMAP and localize auxiliary views using cross-modal matches from MINIMA.
For standard static experiments, we jointly train the scene representation and refine auxiliary-camera poses with RGB poses fixed.
For test-time pose refinement~\cite{wang2024icon}, we optimize only the extrinsics of each auxiliary view against its test image for 300 Adam steps, keeping the scene and RGB poses fixed.
We set $\lambda_{\mathrm{ssim}}=0.2$ and $\lambda_{\mathrm{reproj}}=0.05$ and train for 30K iterations on one NVIDIA GeForce RTX 4090 GPU.
For time conditioning, we use $L=6$ frequency pairs.
Unless otherwise specified, baselines use dataset-provided poses without pose refinement and retain their default optimization settings.
See the supplementary material for details of the thermal branch and pose optimization.

\subsection{Main Multimodal Novel-View Synthesis}
\label{ssec:main_nvs}

\begin{table*}[tp]
    \centering
    \caption{NVS results for the RGB modality on RGBT-Scenes. Best results: \resultFirstLabel{first},~\resultSecondLabel{second}.}
    \label{tab:rgb-thermal}
    \small
    \begin{adjustbox}{max width=\linewidth}
    \begin{tabular}{@{}clccccccccccc}
        \toprule
        \textbf{Metric} & \textbf{Method}
        & \textbf{Dim} & \textbf{DS} & \textbf{Ebk} & \textbf{RB} & \textbf{Trk}
        & \textbf{RK} & \textbf{Bldg} & \textbf{II} & \textbf{Pt} & \textbf{LS} & \textbf{Avg.} \\
        \midrule
        \multirow{5}{*}{PSNR $\uparrow$}
        & 3DGS              & 23.27 & 21.18 & 26.17 & 28.23 & 23.00 & 20.74 & 21.80 & 24.40 & 25.65 & 20.18 & 23.46 \\
        & ThermalGaussian   & 24.38 & 21.76 & 26.85 & 28.12 & 23.66 & 23.14 & 24.19 & 24.55 & 25.48 & 21.71 & 24.38 \\
        & MMOne             & \resultSecond{24.65} & 22.05 & \resultSecond{27.43} & \resultSecond{29.03} & \resultSecond{23.96} & \resultSecond{24.12} & 24.16 & \resultSecond{25.65} & \resultSecond{26.01} & \resultSecond{21.81} & \resultSecond{24.89} \\
        & PhysIR-Splat      & 24.27 & \resultSecond{22.25} & 26.94 & 28.72 & 21.93 & 23.42 & \resultSecond{24.89} & 22.55 & 25.41 & 21.37 & 24.18 \\
        & Ours              & \resultFirst{24.74} & \resultFirst{22.41} & \resultFirst{27.49} & \resultFirst{29.34} & \resultFirst{24.22} & \resultFirst{24.87} & \resultFirst{25.31} & \resultFirst{25.81} & \resultFirst{26.26} & \resultFirst{22.52} & \resultFirst{25.30} \\
        \midrule

        \multirow{5}{*}{SSIM $\uparrow$}
        & 3DGS              & 0.842 & 0.771 & 0.902 & 0.917 & 0.815 & 0.765 & 0.827 & 0.875 & 0.867 & 0.688 & 0.827 \\
        & ThermalGaussian   & 0.858 & 0.797 & 0.905 & \resultSecond{0.920} & 0.832 & 0.822 & 0.849 & 0.884 & 0.855 & \resultSecond{0.739} & 0.846 \\
        & MMOne             & \resultFirst{0.862} & \resultSecond{0.810} & \resultSecond{0.918} & 0.916 & \resultSecond{0.845} & \resultFirst{0.842} & 0.847 & \resultSecond{0.897} & \resultFirst{0.876} & 0.727 & \resultSecond{0.854} \\
        & PhysIR-Splat      & 0.856 & 0.809 & 0.907 & 0.907 & 0.821 & 0.831 & \resultSecond{0.853} & 0.850 & 0.844 & 0.698 & 0.838 \\
        & Ours              & \resultSecond{0.861} & \resultFirst{0.812} & \resultFirst{0.919} & \resultFirst{0.931} & \resultFirst{0.853} & \resultSecond{0.838} & \resultFirst{0.878} & \resultFirst{0.898} & \resultSecond{0.872} & \resultFirst{0.755} & \resultFirst{0.862} \\
        \midrule

        \multirow{5}{*}{LPIPS $\downarrow$}
        & 3DGS              & 0.199 & 0.271 & 0.169 & \resultSecond{0.197} & 0.238 & 0.220 & 0.183 & 0.193 & \resultSecond{0.177} & 0.289 & 0.214 \\
        & ThermalGaussian   & 0.194 & 0.253 & 0.169 & 0.199 & 0.224 & 0.184 & 0.170 & 0.186 & 0.195 & \resultSecond{0.268} & 0.204 \\
        & MMOne             & 0.203 & 0.254 & 0.160 & 0.235 & 0.226 & 0.178 & 0.184 & \resultSecond{0.183} & 0.178 & 0.291 & 0.209 \\
        & PhysIR-Splat      & \resultSecond{0.190} & \resultSecond{0.211} & \resultSecond{0.135} & 0.225 & \resultSecond{0.218} & \resultSecond{0.167} & \resultSecond{0.153} & 0.213 & 0.181 & 0.289 & \resultSecond{0.198} \\
        & Ours              & \resultFirst{0.152} & \resultFirst{0.207} & \resultFirst{0.131} & \resultFirst{0.182} & \resultFirst{0.167} & \resultFirst{0.150} & \resultFirst{0.121} & \resultFirst{0.148} & \resultFirst{0.133} & \resultFirst{0.207} & \resultFirst{0.160} \\
        \bottomrule
    \end{tabular}
    \end{adjustbox}
\end{table*}

\begin{table*}[tp]
    \centering
    \caption{NVS results for the thermal modality on RGBT-Scenes. Best results: \resultFirstLabel{first},~\resultSecondLabel{second}.}
    \label{tab:main-results-thermal}
    \small
    \begin{adjustbox}{max width=\linewidth}
    \begin{tabular}{@{}clccccccccccc}
        \toprule
        \textbf{Metric} & \textbf{Method}
        & \textbf{Dim} & \textbf{DS} & \textbf{Ebk} & \textbf{RB} & \textbf{Trk}
        & \textbf{RK} & \textbf{Bldg} & \textbf{II} & \textbf{Pt} & \textbf{LS} & \textbf{Avg.} \\
        \midrule
        \multirow{5}{*}{PSNR $\uparrow$}
        & 3DGS              & 25.99 & 18.71 & 20.61 & 26.55 & 23.93 & 26.45 & 26.83 & 29.69 & 24.09 & 18.48 & 24.13 \\
        & ThermalGaussian   & 26.46 & 22.28 & 23.31 & 27.17 & 24.57 & 26.33 & 26.72 & 29.86 & 26.16 & 22.27 & 25.51 \\
        & MMOne             & 26.90 & 21.81 & \resultSecond{23.79} & 27.39 & \resultSecond{25.44} & 27.65 & 27.06 & \resultSecond{30.27} & 26.05 & 22.52 & 25.89 \\
        & PhysIR-Splat      & \resultSecond{28.56} & \resultSecond{22.36} & 23.76 & \resultSecond{27.74} & 24.81 & \resultSecond{27.92} & \resultSecond{27.96} & 29.59 & \resultSecond{27.55} & \resultSecond{22.70} & \resultSecond{26.30} \\
        & Ours              & \resultFirst{29.12} & \resultFirst{24.81} & \resultFirst{24.85} & \resultFirst{28.44} & \resultFirst{27.36} & \resultFirst{29.27} & \resultFirst{30.67} & \resultFirst{34.87} & \resultFirst{28.82} & \resultFirst{24.28} & \resultFirst{28.25} \\
        \midrule

        \multirow{5}{*}{SSIM $\uparrow$}
        & 3DGS              & 0.889 & 0.787 & 0.812 & 0.914 & 0.856 & 0.922 & 0.896 & 0.892 & 0.867 & 0.768 & 0.860 \\
        & ThermalGaussian   & 0.886 & 0.835 & 0.862 & 0.919 & 0.849 & 0.922 & 0.888 & 0.896 & 0.883 & 0.850 & 0.879 \\
        & MMOne             & 0.894 & 0.840 & 0.874 & 0.926 & \resultSecond{0.870} & 0.933 & 0.902 & \resultSecond{0.906} & 0.895 & \resultSecond{0.861} & 0.890 \\
        & PhysIR-Splat      & \resultSecond{0.911} & \resultSecond{0.849} & \resultSecond{0.878} & \resultSecond{0.929} & 0.854 & \resultSecond{0.934} & \resultSecond{0.906} & 0.904 & \resultSecond{0.911} & 0.843 & \resultSecond{0.892} \\
        & Ours              & \resultFirst{0.926} & \resultFirst{0.892} & \resultFirst{0.900} & \resultFirst{0.935} & \resultFirst{0.901} & \resultFirst{0.956} & \resultFirst{0.938} & \resultFirst{0.953} & \resultFirst{0.929} & \resultFirst{0.895} & \resultFirst{0.923} \\
        \midrule

        \multirow{5}{*}{LPIPS $\downarrow$}
        & 3DGS              & 0.127 & 0.259 & 0.307 & 0.209 & 0.160 & 0.126 & 0.185 & 0.091 & 0.227 & 0.378 & 0.207 \\
        & ThermalGaussian   & 0.129 & 0.210 & 0.203 & 0.198 & 0.155 & 0.124 & 0.177 & 0.091 & 0.181 & 0.248 & 0.172 \\
        & MMOne             & 0.125 & 0.194 & 0.201 & 0.213 & 0.142 & 0.127 & 0.198 & 0.083 & 0.205 & 0.272 & 0.176 \\
        & PhysIR-Splat      & \resultFirst{0.060} & \resultSecond{0.119} & \resultSecond{0.110} & \resultFirst{0.081} & \resultSecond{0.117} & \resultSecond{0.068} & \resultSecond{0.083} & \resultSecond{0.045} & \resultSecond{0.064} & \resultSecond{0.205} & \resultSecond{0.095} \\
        & Ours              & \resultSecond{0.063} & \resultFirst{0.082} & \resultFirst{0.098} & \resultSecond{0.091} & \resultFirst{0.072} & \resultFirst{0.047} & \resultFirst{0.057} & \resultFirst{0.029} & \resultFirst{0.056} & \resultFirst{0.147} & \resultFirst{0.074} \\
        \bottomrule
    \end{tabular}
    \end{adjustbox}
\end{table*}

\begin{figure*}[tp]
    \centering
    \includegraphics[width=0.90\linewidth]{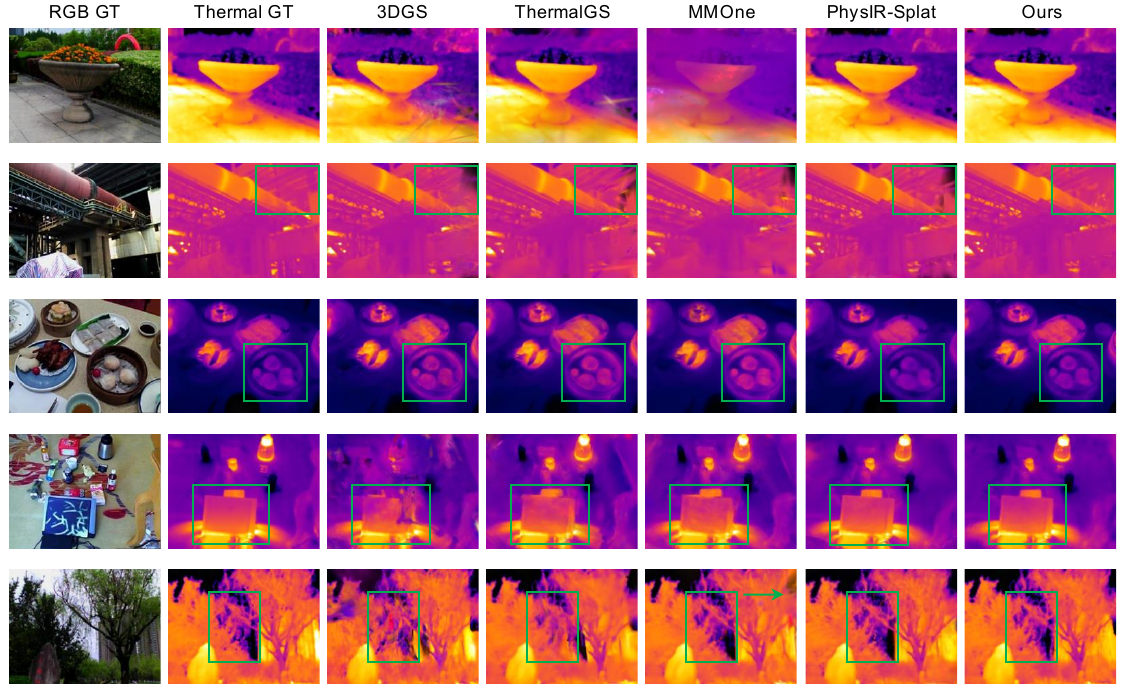}
    \caption{Qualitative RGBT-Scenes comparison.}
    \label{fig:rgbt_scene}
\end{figure*}

\noindent\textbf{RGBT-Scenes.}
We compare PoseSpecGS with per-modality 3DGS~\cite{kerbl2023gaussiansplatting}, ThermalGaussian~\cite{lu2025thermalgaussian}, MMOne~\cite{gu2025mmone}, and PhysIR-Splat~\cite{gao2026physir}.
We reproduce PhysIR-Splat using its released code, as the paper does not report results for all ten scenes.
Tab.~\ref{tab:rgb-thermal} and Tab.~\ref{tab:main-results-thermal} show that PoseSpecGS achieves the best average results across both modalities and all three metrics, with the most pronounced gains in thermal reconstruction.
Fig.~\ref{fig:rgbt_scene} presents qualitative comparisons, showing that PoseSpecGS reconstructs more faithful structural details and more accurate thermal intensities.

\begin{table*}[tp]
    \centering
    \caption{PSNR and SSIM results on representative scenes from MMS-DATA. Best results: \resultFirstLabel{first},~\resultSecondLabel{second}.}
    \label{tab:multi-ms}
    \footnotesize
    \begin{adjustbox}{max width=\linewidth}
    \begin{tabular}{@{}ll*{10}{c}}
        \toprule
        \groupedHeader{\textbf{Scene}} & \groupedHeader{\textbf{Method}}
        & \multicolumn{5}{c}{\textbf{PSNR} $\uparrow$}
        & \multicolumn{5}{c}{\textbf{SSIM} $\uparrow$} \\
        \cmidrule(lr){3-7}\cmidrule(lr){8-12}
        & & \textcolor{modRGB}{\textbf{RGB}} & \textcolor{modMono}{\textbf{Mono}} & \textcolor{modNIR}{\textbf{NIR}} & \textcolor{modPolar}{\textbf{Polar}} & \textcolor{modMS}{\textbf{MS}} & \textcolor{modRGB}{\textbf{RGB}} & \textcolor{modMono}{\textbf{Mono}} & \textcolor{modNIR}{\textbf{NIR}} & \textcolor{modPolar}{\textbf{Polar}} & \textcolor{modMS}{\textbf{MS}} \\
        \midrule
        \multirow{5}{*}{Bouquet} & Scaffold-GS, per modality & 27.50 & 25.14 & 27.90 & 25.97 & 27.57 & 0.936 & 0.930 & 0.948 & \resultSecond{0.940} & \resultSecond{0.927} \\
         & MS-Splatting & 22.94 & 19.39 & 20.70 & 20.53 & 19.90 & 0.811 & 0.789 & 0.799 & 0.817 & 0.744 \\
         & X-NeRF & 26.16 & N/A & 27.46 & N/A & 24.09 & 0.874 & N/A & 0.866 & N/A & 0.772 \\
         & MMS & \resultSecond{29.45} & \resultSecond{31.78} & \resultSecond{34.20} & \resultSecond{28.48} & \resultSecond{29.26} & \resultSecond{0.937} & \resultSecond{0.956} & \resultSecond{0.971} & 0.932 & 0.923 \\
         & Ours & \resultFirst{36.68} & \resultFirst{34.55} & \resultFirst{36.27} & \resultFirst{34.13} & \resultFirst{34.47} & \resultFirst{0.977} & \resultFirst{0.974} & \resultFirst{0.981} & \resultFirst{0.974} & \resultFirst{0.966} \\
        \midrule
        \multirow{5}{*}{Forest Gang 2} & Scaffold-GS, per modality & \resultSecond{31.59} & 26.68 & 27.94 & 24.89 & 30.16 & \resultSecond{0.966} & 0.951 & 0.959 & 0.941 & 0.946 \\
         & MS-Splatting & 26.78 & 20.99 & 21.44 & 22.18 & 22.35 & 0.882 & 0.817 & 0.817 & 0.838 & 0.806 \\
         & X-NeRF & 25.82 & N/A & 26.32 & N/A & 23.86 & 0.875 & N/A & 0.869 & N/A & 0.795 \\
         & MMS & 31.47 & \resultSecond{32.41} & \resultSecond{33.16} & \resultSecond{32.85} & \resultSecond{30.79} & 0.945 & \resultSecond{0.959} & \resultSecond{0.972} & \resultSecond{0.946} & \resultSecond{0.948} \\
         & Ours & \resultFirst{34.89} & \resultFirst{33.38} & \resultFirst{35.20} & \resultFirst{33.36} & \resultFirst{32.85} & \resultFirst{0.970} & \resultFirst{0.972} & \resultFirst{0.981} & \resultFirst{0.970} & \resultFirst{0.963} \\
        \midrule
        \multirow{5}{*}{Fruits} & Scaffold-GS, per modality & 32.61 & 30.10 & 31.07 & 27.98 & 31.19 & 0.967 & 0.957 & \resultSecond{0.967} & 0.957 & 0.945 \\
         & MS-Splatting & 26.07 & 18.99 & 19.20 & 18.64 & 19.10 & 0.867 & 0.784 & 0.776 & 0.792 & 0.736 \\
         & X-NeRF & 27.91 & N/A & 27.73 & N/A & 25.57 & 0.899 & N/A & 0.882 & N/A & 0.810 \\
         & MMS & \resultSecond{35.30} & \resultSecond{33.64} & \resultFirst{34.82} & \resultSecond{32.79} & \resultFirst{34.15} & \resultSecond{0.971} & \resultSecond{0.966} & \resultFirst{0.980} & \resultSecond{0.960} & \resultSecond{0.959} \\
         & Ours & \resultFirst{37.44} & \resultFirst{34.51} & \resultSecond{34.30} & \resultFirst{33.19} & \resultSecond{34.04} & \resultFirst{0.980} & \resultFirst{0.972} & 0.966 & \resultFirst{0.972} & \resultFirst{0.965} \\
        \midrule
        \multirow{5}{*}{Average} & Scaffold-GS, per modality & 30.57 & 27.30 & 28.97 & 26.28 & 29.64 & \resultSecond{0.956} & 0.946 & 0.958 & \resultSecond{0.946} & 0.939 \\
         & MS-Splatting & 25.26 & 19.79 & 20.45 & 20.45 & 20.45 & 0.853 & 0.797 & 0.797 & 0.816 & 0.762 \\
         & X-NeRF & 26.63 & N/A & 27.17 & N/A & 24.51 & 0.883 & N/A & 0.872 & N/A & 0.792 \\
         & MMS & \resultSecond{32.07} & \resultSecond{32.61} & \resultSecond{34.06} & \resultSecond{31.37} & \resultSecond{31.40} & 0.951 & \resultSecond{0.960} & \resultSecond{0.974} & \resultSecond{0.946} & \resultSecond{0.943} \\
         & Ours & \resultFirst{36.34} & \resultFirst{34.15} & \resultFirst{35.26} & \resultFirst{33.56} & \resultFirst{33.79} & \resultFirst{0.976} & \resultFirst{0.973} & \resultFirst{0.976} & \resultFirst{0.972} & \resultFirst{0.965} \\
        \bottomrule
    \end{tabular}
    \end{adjustbox}
\end{table*}

\begin{table}[tbp]
    \centering
    \caption{PSNR averaged over all 32 MMS-DATA scenes. Best results: \resultFirstLabel{first},~\resultSecondLabel{second}.}
    \label{tab:avg-32-scenes-psnr}
    \footnotesize
    \begin{adjustbox}{max width=\linewidth}
    \begin{tabular}{@{}lccccc}
        \toprule
        \textbf{Method} & \textcolor{modRGB}{\textbf{RGB}} & \textcolor{modMono}{\textbf{Mono}} & \textcolor{modNIR}{\textbf{NIR}} & \textcolor{modPolar}{\textbf{Polar}} & \textcolor{modMS}{\textbf{MS}} \\
        \midrule
        Scaffold-GS, per modality & 28.64 & 26.88 & 28.06 & 25.60 & 27.32 \\
        MS-Splatting & 22.81 & 18.24 & 18.75 & 19.08 & 18.94 \\
        X-NeRF       & 25.73 & N/A & 26.97 & N/A & 23.63 \\
        MMS          & \resultSecond{32.34} & \resultSecond{32.43} & \resultSecond{33.81} & \resultSecond{29.79} & \resultSecond{30.05} \\
        Ours         & \resultFirst{34.54} & \resultFirst{32.61} & \resultFirst{34.01} & \resultFirst{32.12} & \resultFirst{32.51} \\
        \bottomrule
    \end{tabular}
    \end{adjustbox}
\end{table}

\begin{figure*}[tp]
    \centering
    \includegraphics[width=0.90\linewidth]{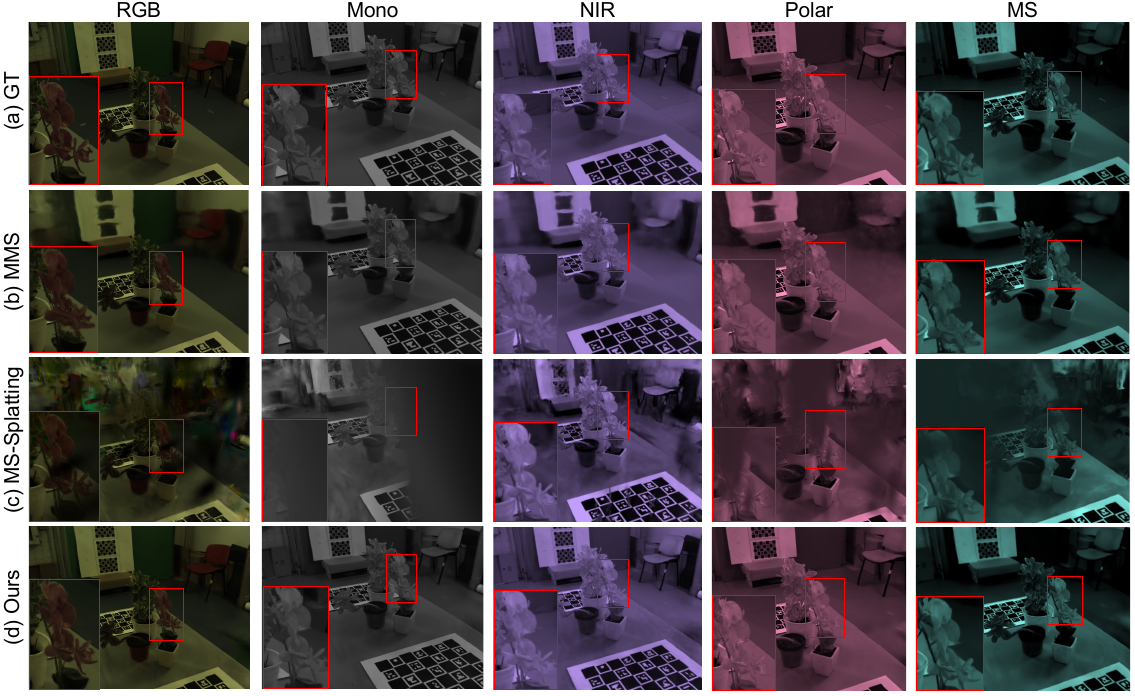}
    \caption{Qualitative MMS-DATA comparison.}
    \label{fig:mms_data}
\end{figure*}

\noindent\textbf{MMS-DATA.}
We compare against X-NeRF~\cite{poggi2022xnerf}, MMS~\cite{lincetto2025multimodalstudio}, MS-Splatting~\cite{meyer2025multispectralgs}, and per-modality Scaffold-GS~\cite{lu2024scaffoldgs}.
Unless otherwise specified, MMS-DATA evaluations use demosaicked images with dataset-provided foreground masks.
X-NeRF is evaluated only on the modalities it supports.
For visualization of MMS-DATA, Polar and MS images are averaged over all channels for both ground truth and predictions.
Tab.~\ref{tab:multi-ms} and Tab.~\ref{tab:avg-32-scenes-psnr} show that PoseSpecGS achieves the strongest average results across the five evaluated modality groups, while Fig.~\ref{fig:mms_data} shows fewer artifacts and sharper structures.
On the three scenes in Tab.~\ref{tab:multi-ms}, PoseSpecGS uses 74.4--77.7\% less model storage than per-modality Scaffold-GS.

\begin{table*}[tp]
    \centering
    \caption{NVS results on the MS-Splatting dataset. Best results: \resultFirstLabel{first},~\resultSecondLabel{second}.}
    \label{tab:ms-splatting-spectral}
    \small
    \begin{adjustbox}{max width=\linewidth}
    \begin{tabular}{@{}l*{16}{c}}
        \toprule
        \groupedHeader{\textbf{Method}} & \multicolumn{6}{c}{\textbf{PSNR} $\uparrow$} & \multicolumn{6}{c}{\textbf{SSIM} $\uparrow$} & \groupedHeader{\textbf{SAM} $\downarrow$} & \groupedHeader{\textbf{SCM} $\uparrow$} & \groupedHeader{\textbf{SID} $\downarrow$} & \groupedHeader{\shortstack{\textbf{Iterations} $\downarrow$}} \\
        \cmidrule(lr){2-7} \cmidrule(lr){8-13}
        & \textbf{All} & \textbf{RGB} & \textbf{G} & \textbf{R} & \textbf{RE} & \textbf{NIR} & \textbf{All} & \textbf{RGB} & \textbf{G} & \textbf{R} & \textbf{RE} & \textbf{NIR} & & & & \\
        \midrule
        3DGS, per modality & 23.62 & 20.86 & 22.92 & 25.23 & 23.33 & 25.75 & 0.721 & 0.623 & 0.667 & 0.769 & 0.730 & 0.815 & 0.146 & 0.812 & 0.044 & 30K $\times$ 5 \\
        ThermalGaussian(MS) & 24.18 & 20.17 & 24.04 & 26.09 & 24.14 & 26.50 & 0.718 & 0.564 & 0.695 & 0.788 & 0.732 & 0.814 & 0.127 & 0.843 & 0.035 & \resultSecond{120K} \\
        TIMS & 24.99 & \resultSecond{21.29} & 24.62 & 26.61 & 25.07 & 27.42 & 0.755 & \resultSecond{0.647} & 0.719 & 0.810 & 0.766 & 0.834 & 0.116 & 0.860 & 0.031 & \resultSecond{120K} \\
        FeatSplat(MS) & 25.20 & 20.75 & 25.12 & 27.49 & 25.13 & 27.57 & \resultSecond{0.766} & 0.641 & \resultSecond{0.733} & \resultSecond{0.828} & \resultSecond{0.781} & 0.848 & 0.114 & 0.879 & 0.026 & \resultSecond{120K} \\
        MS-Splatting & \resultSecond{25.65} & 21.17 & \resultSecond{25.42} & \resultSecond{27.79} & \resultSecond{25.79} & \resultSecond{28.13} & 0.763 & 0.633 & 0.729 & 0.827 & 0.780 & \resultSecond{0.849} & \resultSecond{0.109} & \resultSecond{0.888} & \resultSecond{0.024} & \resultSecond{120K} \\
        Ours & \resultFirst{26.52} & \resultFirst{21.85} & \resultFirst{26.53} & \resultFirst{28.59} & \resultFirst{26.70} & \resultFirst{28.94} & \resultFirst{0.798} & \resultFirst{0.659} & \resultFirst{0.783} & \resultFirst{0.855} & \resultFirst{0.816} & \resultFirst{0.877} & \resultFirst{0.094} & \resultFirst{0.902} & \resultFirst{0.017} & \resultFirst{30K} \\
        \bottomrule
    \end{tabular}
    \end{adjustbox}
\end{table*}

\begin{table}[tbp]
    \centering
    \caption{Average PSNR and SSIM on 32 MMS-DATA scenes with pose refinement for all methods. Best results: \resultFirstLabel{first}, \resultSecondLabel{second}.}
    \label{tab:fixed-pose}
    \footnotesize
    \begin{adjustbox}{max width=\linewidth}
    \begin{tabular}{@{}llccccc}
        \toprule
        \textbf{Metric} & \textbf{Method} & \textcolor{modRGB}{\textbf{RGB}} & \textcolor{modMono}{\textbf{Mono}} & \textcolor{modNIR}{\textbf{NIR}} & \textcolor{modPolar}{\textbf{Polar}} & \textcolor{modMS}{\textbf{MS}} \\
        \midrule
        \multirow{4}{*}{PSNR $\uparrow$}
        & 3DGS, per modality & \resultSecond{33.78} & \resultSecond{30.19} & 30.17 & \resultSecond{29.58} & 25.44 \\
        & Scaffold-GS, per modality & 31.22 & 28.28 & 29.61 & 27.23 & 26.08 \\
        & MS-Splatting & 32.14 & 29.60 & \resultSecond{31.10} & 29.55 & \resultSecond{29.74} \\
        & Ours & \resultFirst{34.54} & \resultFirst{32.61} & \resultFirst{34.01} & \resultFirst{32.12} & \resultFirst{32.51} \\
        \midrule
        \multirow{4}{*}{SSIM $\uparrow$}
        & 3DGS, per modality & \resultFirst{0.972} & \resultSecond{0.957} & 0.949 & \resultSecond{0.954} & 0.869 \\
        & Scaffold-GS, per modality & 0.967 & 0.950 & 0.946 & 0.943 & 0.878 \\
        & MS-Splatting & 0.961 & 0.949 & \resultSecond{0.960} & 0.952 & \resultSecond{0.934} \\
        & Ours & \resultSecond{0.970} & \resultFirst{0.964} & \resultFirst{0.963} & \resultFirst{0.964} & \resultFirst{0.957} \\
        \bottomrule
    \end{tabular}
    \end{adjustbox}
\end{table}

For the controlled comparison in Tab.~\ref{tab:fixed-pose}, all four methods start from the same camera poses obtained through our RGB-backbone initialization pipeline on all 32 MMS-DATA scenes.
Each method independently refines its auxiliary-camera poses during training using our pose optimization implementation and follows the same test-time pose-refinement protocol described in Sec.~\ref{ssec:datasets}.
Tab.~\ref{tab:fixed-pose} shows that PoseSpecGS retains the best overall quality among these pose-refining methods.

\noindent\textbf{MS-Splatting dataset.}
Tab.~\ref{tab:ms-splatting-spectral} compares PoseSpecGS with per-modality 3DGS, TIMS~\cite{grun2025multispectralintegration}, MS-Splatting~\cite{meyer2025multispectralgs}, ThermalGaussian(MS), and FeatSplat(MS)~\cite{martins2024featsplat}, with (MS) denoting multispectral adaptations implemented by MS-Splatting.
PoseSpecGS achieves the best PSNR/SSIM and spectral metrics with 30K iterations, compared with 120K for the joint baselines.

\subsection{Extensibility to Time-Varying RGB--Thermal Scenes}
\label{ssec:temporal_extensibility}

\begin{table}[tbp]
    \centering
    \caption{Average dynamic NVS results for the thermal modality on the RHD dataset. Best results: \resultFirstLabel{first},~\resultSecondLabel{second}.}
    \label{tab:rhd-thermal-results}
    \footnotesize
    \begin{adjustbox}{max width=\linewidth}
    \begin{tabular}{@{}lccc}
        \toprule
        \textbf{Method} & \textbf{PSNR} $\uparrow$ & \textbf{SSIM} $\uparrow$ & \textbf{LPIPS} $\downarrow$ \\
        \midrule
        3DGS & 32.16 & 0.978 & 0.078 \\
        Mip-Splatting & 31.51 & 0.976 & 0.085 \\
        Thermal3D-GS & 34.68 & 0.983 & 0.072 \\
        4DGS & 33.94 & 0.972 & 0.076 \\
        NTR-Gaussian & 34.96 & 0.981 & 0.089 \\
        ETGS & \resultSecond{40.68} & \resultSecond{0.989} & \resultSecond{0.050} \\
        Ours & \resultFirst{43.01} & \resultFirst{0.992} & \resultFirst{0.038} \\
        \bottomrule
    \end{tabular}
    \end{adjustbox}
\end{table}

\begin{figure*}[tp]
    \centering
    \includegraphics[width=0.94\linewidth]{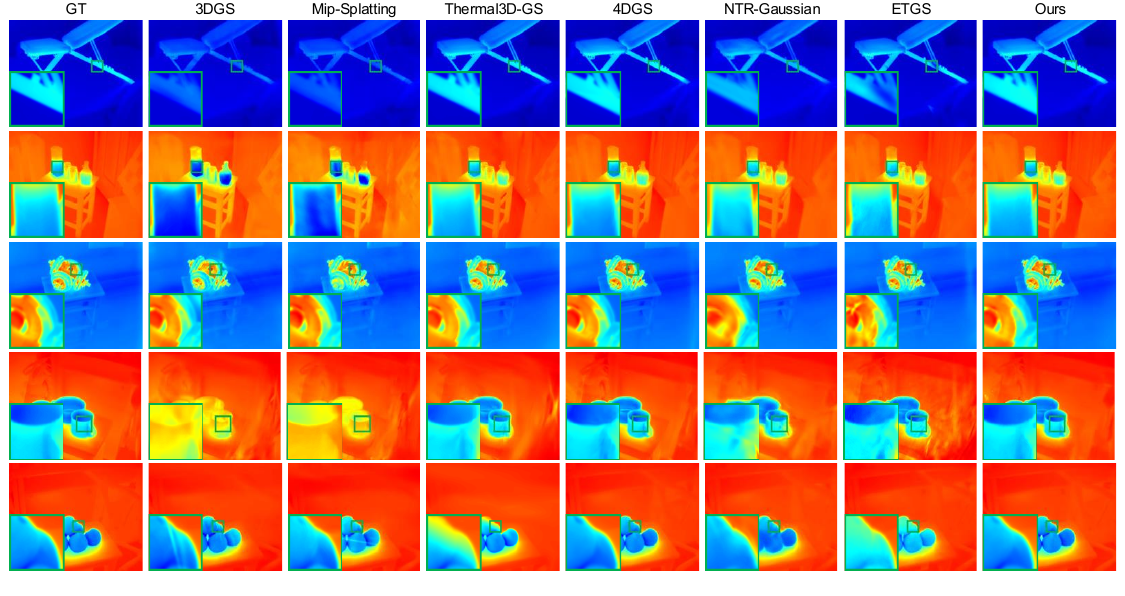}
    \caption{Qualitative thermal comparison on the RHD dataset (pseudocolor visualization).}
    \label{fig:rhd_comparison}
\end{figure*}

We evaluate the time-conditioned extension on the RHD dataset for joint RGB and time-varying thermal reconstruction.
This extension preserves the core separation between changing scene appearance and a stable channel mapping by conditioning thermal features and opacity on time to capture thermal evolution, while keeping geometry and response operators time-independent.
We use the camera poses from the dataset and disable pose optimization.
Tab.~\ref{tab:rhd-thermal-results} compares PoseSpecGS with 3DGS, Mip-Splatting~\cite{yu2024mipsplatting}, Thermal3D-GS~\cite{chen2024thermal3dgs}, 4DGS~\cite{wu2024dynamic4dgs}, NTR-Gaussian~\cite{yang2025ntrgaussian}, and ETGS~\cite{wang2026etgs} for thermal reconstruction.
PoseSpecGS achieves the best average thermal results across all three metrics, while Fig.~\ref{fig:rhd_comparison} shows fewer floaters and more accurate dynamic thermal intensities, demonstrating the representation's extensibility to time-varying RGB--thermal scenes.

\begin{table*}[tp]
    \centering
    \caption{Representation ablations averaged over representative MMS-DATA scenes. Parentheses show changes from Ours (\textcolor{red}{red}: lower; \textcolor{green!50!black}{green}: equal or higher).}
    \label{tab:representation-ablation}
    \footnotesize
    \begin{adjustbox}{max width=\linewidth}
    \begin{tabular}{@{}l*{10}{@{\enspace}c}@{}}
        \toprule
        \groupedHeader{\textbf{Configuration}}
        & \multicolumn{5}{c}{\textbf{PSNR} $\uparrow$}
        & \multicolumn{5}{c}{\textbf{SSIM} $\uparrow$} \\
        \cmidrule(lr){2-6} \cmidrule(lr){7-11}
        & \textcolor{modRGB}{\textbf{RGB}} & \textcolor{modMono}{\textbf{Mono}} & \textcolor{modNIR}{\textbf{NIR}} & \textcolor{modPolar}{\textbf{Polar}} & \textcolor{modMS}{\textbf{MS}}
        & \textcolor{modRGB}{\textbf{RGB}} & \textcolor{modMono}{\textbf{Mono}} & \textcolor{modNIR}{\textbf{NIR}} & \textcolor{modPolar}{\textbf{Polar}} & \textcolor{modMS}{\textbf{MS}} \\
        \midrule
        Intensity compositing & 34.73\,\ablationDecrease{1.61} & 31.78\,\ablationDecrease{2.37} & 34.29\,\ablationDecrease{0.97} & 32.70\,\ablationDecrease{0.86} & 32.49\,\ablationDecrease{1.30} & 0.973\,\ablationDecrease{0.003} & 0.966\,\ablationDecrease{0.007} & 0.975\,\ablationDecrease{0.001} & 0.969\,\ablationDecrease{0.003} & 0.959\,\ablationDecrease{0.006} \\
        Modality-specific feature decoding & 33.85\,\ablationDecrease{2.49} & 31.67\,\ablationDecrease{2.48} & 33.67\,\ablationDecrease{1.59} & 32.19\,\ablationDecrease{1.37} & 31.85\,\ablationDecrease{1.94} & 0.970\,\ablationDecrease{0.006} & 0.964\,\ablationDecrease{0.009} & 0.974\,\ablationDecrease{0.002} & 0.967\,\ablationDecrease{0.005} & 0.954\,\ablationDecrease{0.011} \\
        Joint response MLP & 35.44\,\ablationDecrease{0.90} & 33.29\,\ablationDecrease{0.86} & 35.19\,\ablationDecrease{0.07} & 32.91\,\ablationDecrease{0.65} & 32.76\,\ablationDecrease{1.03} & 0.974\,\ablationDecrease{0.002} & 0.971\,\ablationDecrease{0.002} & \textbf{0.979}\,\ablationIncrease{0.003} & 0.970\,\ablationDecrease{0.002} & 0.962\,\ablationDecrease{0.003} \\
        \midrule
        Ours & \textbf{36.34} & \textbf{34.15} & \textbf{35.26} & \textbf{33.56} & \textbf{33.79} & \textbf{0.976} & \textbf{0.973} & 0.976 & \textbf{0.972} & \textbf{0.965} \\
        \bottomrule
    \end{tabular}
    \end{adjustbox}
\end{table*}

\begin{table*}[tp]
    \centering
    \caption{Alignment ablations averaged over representative MMS-DATA scenes. Each row below Ours additionally removes its named component; parentheses show changes from Ours (\textcolor{red}{red}: lower; \textcolor{green!50!black}{green}: equal or higher).}
    \label{tab:alignment-ablation}
    \footnotesize
    \begin{adjustbox}{max width=\linewidth}
    \begin{tabular}{@{}l*{10}{@{\enspace}c}@{}}
        \toprule
        \groupedHeader{\textbf{Configuration}}
        & \multicolumn{5}{c}{\textbf{PSNR} $\uparrow$}
        & \multicolumn{5}{c}{\textbf{SSIM} $\uparrow$} \\
        \cmidrule(lr){2-6} \cmidrule(lr){7-11}
        & \textcolor{modRGB}{\textbf{RGB}} & \textcolor{modMono}{\textbf{Mono}} & \textcolor{modNIR}{\textbf{NIR}} & \textcolor{modPolar}{\textbf{Polar}} & \textcolor{modMS}{\textbf{MS}}
        & \textcolor{modRGB}{\textbf{RGB}} & \textcolor{modMono}{\textbf{Mono}} & \textcolor{modNIR}{\textbf{NIR}} & \textcolor{modPolar}{\textbf{Polar}} & \textcolor{modMS}{\textbf{MS}} \\
        \midrule
        Ours & \textbf{36.34} & \textbf{34.15} & \textbf{35.26} & \textbf{33.56} & \textbf{33.79} & \textbf{0.976} & \textbf{0.973} & \textbf{0.976} & \textbf{0.972} & \textbf{0.965} \\
        \midrule
        $-$ RGB-guided reprojection consistency & 35.34\,\ablationDecrease{1.00} & 34.09\,\ablationDecrease{0.06} & 34.59\,\ablationDecrease{0.67} & 33.39\,\ablationDecrease{0.17} & 33.13\,\ablationDecrease{0.66} & 0.975\,\ablationDecrease{0.001} & 0.971\,\ablationDecrease{0.002} & 0.972\,\ablationDecrease{0.004} & \textbf{0.972}\,\ablationIncrease{0.000} & 0.964\,\ablationDecrease{0.001} \\
        $-$ Pose refinement & 34.23\,\ablationDecrease{2.11} & 32.00\,\ablationDecrease{2.15} & 29.00\,\ablationDecrease{6.26} & 27.59\,\ablationDecrease{5.97} & 25.56\,\ablationDecrease{8.23} & 0.968\,\ablationDecrease{0.008} & 0.957\,\ablationDecrease{0.016} & 0.926\,\ablationDecrease{0.050} & 0.939\,\ablationDecrease{0.033} & 0.884\,\ablationDecrease{0.081} \\
        $-$ RGB backbone localization & 21.18\,\ablationDecrease{15.16} & 21.99\,\ablationDecrease{12.16} & 25.62\,\ablationDecrease{9.64} & 23.27\,\ablationDecrease{10.29} & 22.16\,\ablationDecrease{11.63} & 0.755\,\ablationDecrease{0.221} & 0.801\,\ablationDecrease{0.172} & 0.875\,\ablationDecrease{0.101} & 0.840\,\ablationDecrease{0.132} & 0.740\,\ablationDecrease{0.225} \\
        \bottomrule
    \end{tabular}
    \end{adjustbox}
\end{table*}

\subsection{Cross-Scene One-to-Multimodal Transfer under RGB-Only Supervision}
\label{ssec:representation_exp}

\begin{table}[tbp]
    \centering
    \caption{Average cross-scene NVS results on five held-out MMS-DATA scenes.}
    \label{tab:rgb-only-cross-scene}
    \footnotesize
    \begin{adjustbox}{max width=\linewidth}
    \begin{tabular}{@{}llcccc@{}}
        \toprule
        \textbf{Metric} & \textbf{Method} & \textcolor{modRGB}{\textbf{RGB}} & \textcolor{modMono}{\textbf{Mono}} & \textcolor{modNIR}{\textbf{NIR}} & \textcolor{modMS}{\textbf{MS}} \\
        \midrule
        \multirow{2}{*}{PSNR $\uparrow$}
        & SPoILeR & 30.07 & 25.78 & 26.55 & \textbf{25.45} \\
        & Ours & \textbf{31.66} & \textbf{26.55} & \textbf{27.25} & 25.17 \\
        \midrule
        \multirow{2}{*}{SSIM $\uparrow$}
        & SPoILeR & N/A & 0.880 & 0.870 & N/A \\
        & Ours & N/A & \textbf{0.889} & \textbf{0.905} & N/A \\
        \bottomrule
    \end{tabular}
    \end{adjustbox}
\end{table}

To evaluate our method's ability to encode transferable cross-modal information, we follow SPoILeR's supervision, regularization, and evaluation protocol on MMS-DATA~\cite{lincetto2026spoiler}: pretraining on RGB, Mono, NIR, and nine-channel MS from 27 scenes, followed by synthesis of unobserved modalities in 5 held-out scenes under RGB-only supervision.
For each held-out scene, we fix camera poses and fit only scene-specific parameters to RGB images, keeping the pretrained spatial basis field, decoders, and response mappings frozen.
As shown in Tab.~\ref{tab:rgb-only-cross-scene}, PoseSpecGS outperforms SPoILeR in RGB/Mono/NIR, while trailing by only 0.28 dB in MS PSNR.
The small MS gap may stem from the greater sensitivity of our compact response operators to variations in the spectral feature distribution when generalizing highly diverse MS channels from RGB-only supervision; the MS response operator has only 0.29k trainable parameters, whereas SPoILeR's three-layer MLP has 5.97k.
We evaluate our checkpoint after 10K pretraining iterations per scene and use the published SPoILeR results~\cite{lincetto2026spoiler} (1M iterations over 27 scenes, or about 37K per scene).

\subsection{Ablation Studies}
\label{ssec:ablations}

\noindent\textbf{Effectiveness of representation design.}
We evaluate three rendering variants on the representative MMS-DATA scenes in Tab.~\ref{tab:multi-ms}.
Intensity compositing uses view-dependent per-modality color decoders and alpha-composites their sigmoid-mapped Gaussian intensities.
Modality-specific feature decoding assigns each modality a separate spectral-feature decoder while sharing anchor codes and geometry.
Joint response MLP maps 32-dimensional composited spectral features jointly to all output channels.
Tab.~\ref{tab:representation-ablation} shows that the full model achieves the best overall reconstruction quality among these variants.
These results and those in Sec.~\ref{ssec:representation_exp} support compact response operators for reconstruction and cross-scene transfer.
See the supplementary material for cross-scene reuse and few-shot channel adaptation.

\noindent\textbf{Effectiveness of Cross-Modal Alignment.}
On the same scenes, we first remove cross-modal RGB-guided reprojection consistency, then additionally disable train- and test-time pose refinement, and finally remove RGB backbone localization and use the dataset-provided poses directly.
Tab.~\ref{tab:alignment-ablation} shows that overall reconstruction quality declines as these components are cumulatively removed, demonstrating the contribution of Cross-Modal Alignment to NVS quality.

\section{Conclusion}
\label{sec:conclusion}

We presented PoseSpecGS, a pose-aligned Gaussian splatting method with spectrum-response rendering for multimodal novel-view synthesis.
Spectrum-Response Rendering synthesizes modality-specific images from shared Gaussian spectral features using compact modality-channel response operators.
Cross-Modal Alignment registers auxiliary cameras and jointly optimizes poses and scene parameters with RGB-guided reprojection consistency, without known rig extrinsics or synchronization.
The representation supports static and time-conditioned multimodal reconstruction.
Moreover, response operators pretrained across scenes enable zero-shot one-to-multimodal transfer under RGB-only supervision.
Experiments demonstrate state-of-the-art reconstruction quality on the evaluated benchmarks with reduced model storage and fewer training iterations.
As a limitation, time-conditioned reconstruction assumes fixed geometry.
Future work includes extending PoseSpecGS to deforming scenes and scaling multimodal pretraining to improve zero-shot cross-scene one-to-multimodal generalization.

{
    \small
    \bibliographystyle{ieeenat_fullname}
    \bibliography{main}
}

\end{document}